\documentclass[conference]{IEEEtran}
\usepackage{times}
\usepackage{graphicx}
\usepackage{capt-of}
\usepackage{amsmath}

\usepackage[numbers]{natbib}
\usepackage{multicol}
\usepackage[bookmarks=true]{hyperref}
\usepackage{booktabs}    

\usepackage{amssymb}     

\usepackage{multirow}    

\hypersetup{
   pdfauthor={Jiadong Pan, Juncheng Mu, Boyi Li},
   pdftitle={EvoDex: Unlocking Complex Dexterous Manipulation with Self-Evolving Agents}
}

\begin{document}

\title{EvoDex: Unlocking Complex Dexterous Manipulation with Self-Evolving Agents}


\author{%
  \IEEEauthorblockN{
    Jiadong Pan\textsuperscript{1,*},
    Juncheng Mu\textsuperscript{2,*},
    and Boyi Li\textsuperscript{1,\dag}
  }
  \IEEEauthorblockA{
    \textsuperscript{1}The Chinese University of Hong Kong \qquad
    \textsuperscript{2}Tsinghua University
  }
  \IEEEauthorblockA{\footnotesize
    \textsuperscript{*}Equal contribution. \quad
    \textsuperscript{\dag}Corresponding author.
  }
}



%

\IEEEoverridecommandlockouts
\IEEEaftertitletext{%
  \begin{minipage}{\textwidth}
    \centering
    \includegraphics[width=\linewidth]{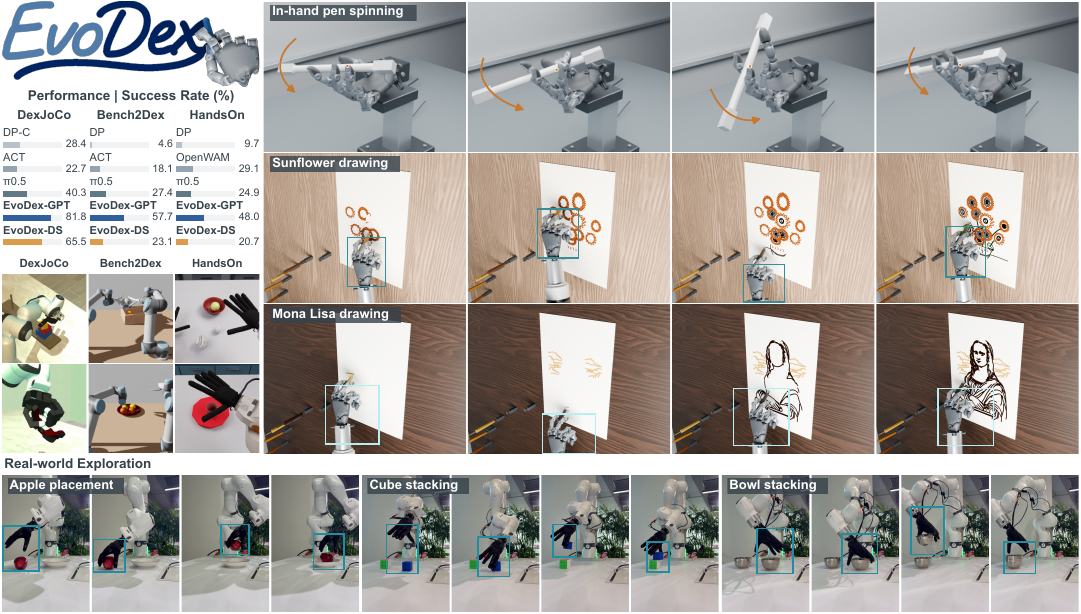}
    \captionof{figure}{
    EvoDex unlocks complex dexterous manipulation capabilities in MLLM-based agents by integrating contact-grounded reasoning, physics-guided imagination, and autonomous skill evolution, enabling diverse behaviors across benchmark tasks, in-hand manipulation, and real-world robotic tasks.
    }
    \label{fig:prefix}
  \end{minipage}%
}
\maketitle


\begin{abstract}

Despite recent advances in multimodal large language models (MLLMs) and coding agents, complex dexterous manipulation remains challenging due to intricate contact dynamics and multi-finger coordination. We introduce EvoDex, a self-evolving agent framework that integrates within-task refinement and across-task capability evolution. Within tasks, EvoDex leverages contact-grounded dexterous reasoning and physics-guided action imagination to plan and refine manipulation strategies. 
Through autonomous exploration, it transforms self-diagnosed capability gaps into targeted practice and progressively accumulates manipulation skills and physical knowledge through interaction and verification.
Experiments on DexJoCo, Bench2Dex, and HandsOn demonstrate its effectiveness across foundation models. Notably, EvoDex achieves 81.8\% success on DexJoCo (Rand-Full), while the cost-efficient DeepSeek-V4.1-Flash achieves 65.5\%, outperforming the Base Agent by 38.2 percentage points after 16 exploration rounds. Further experiments demonstrate progressive skill accumulation, complex in-hand manipulation, and 78.3\% success across three real-world tasks. These results highlight the potential of self-evolving agents to acquire dexterous manipulation capabilities through physical interaction. The project page is available at \url{https://matrix0721.github.io/Evodex_page/}.
\end{abstract}

\IEEEpeerreviewmaketitle


\section{Introduction}








Recent advances in multimodal large language models (MLLMs)~\cite{driess2023palme} and coding agents~\cite{liang2023code,jia2026agent} have opened up new possibilities for robotic manipulation. Leveraging their spatial understanding, reasoning, and code-generation capabilities, these agents have achieved promising results in gripper-based manipulation, particularly in tasks involving object localization, spatial reasoning, and geometric planning~\cite{huang2023voxposer,chu2026openrua}. However, extending these successes to complex dexterous manipulation remains challenging, as multi-fingered hands require fine-grained contact reasoning, precise finger coordination, and adaptive physical interaction~\cite{openai2020learning,jiang2024contact}. This disparity raises a fundamental question: how can we better translate the reasoning capabilities of MLLM-based agents into complex dexterous manipulation?


Existing approaches provide complementary solutions to robotic manipulation. Skill-based language planners select from predefined behaviors~\cite{ichter2023saycan,singh2023progprompt}, while recent coding agents synthesize and refine executable manipulation programs through interaction~\cite{huang2026rax,you2026embodiedswe,ruan2026pyruadex}. Self-evolving harnesses further enable agents to retain experience and improve their capabilities across tasks~\cite{wang2026harnesspai,deng2026dynaharness,song2026embodiedrsi}. However, effectively integrating dexterous contact reasoning, predictive physical feedback, and capability evolution within a unified agent framework remains an important challenge.


Our key insight is that dexterous and physical priors can facilitate the translation of agent reasoning into coordinated multi-finger manipulation, while interaction feedback provides opportunities for discovering and acquiring new skills. Based on this insight, we introduce EvoDex, a self-evolving agent framework for complex dexterous manipulation. EvoDex operates through two interconnected loops: within-task refinement and across-task capability evolution.

Within each task, EvoDex employs \textbf{Contact-Grounded Dexterous Reasoning} to generate contact-aware manipulation strategies and \textbf{Physics-Guided Action Imagination} to evaluate candidate actions before execution. Execution feedback further informs strategy refinement and physical model updates. 
Through iterative exploration, EvoDex identifies capability gaps, conducts targeted practice, and progressively expands its repertoire of manipulation skills and physical knowledge. A verification mechanism assesses candidate capability updates before incorporating them into the agent's persistent capability state.

We evaluate EvoDex on DexJoCo~\cite{wang2026dexjoco}, Bench2Dex~\cite{yang2026bench2dex}, and HandsOn~\cite{luo2026handson}, together with in-hand manipulation tasks and real-world robotic experiments. With GPT-6.1 Sol, EvoDex achieves success rates of 81.8\%, 57.7\%, and 48.0\% on DexJoCo (Rand-Full), Bench2Dex, and HandsOn (Core-50), respectively, outperforming the strongest baseline on HandsOn by 18.9 pp. The cost-efficient DeepSeek-V4.1-Flash achieves 65.5\%, 23.1\%, and 20.7\%, respectively. Progressive performance gains and skill accumulation during autonomous exploration further highlight the potential of interaction-driven capability evolution.

Our contributions are summarized as follows:
\begin{enumerate}
    \item We introduce EvoDex, a self-evolving agent framework for complex dexterous manipulation integrating within-task refinement and across-task capability evolution.
    \item We develop contact-grounded dexterous reasoning and physics-guided action imagination to facilitate coordinated multi-finger manipulation.
    \item We establish an autonomous capability evolution mechanism that transforms self-diagnosed capability gaps into targeted practice, progressive skill acquisition, and physical knowledge refinement.
    \item We evaluate EvoDex across three dexterous manipulation benchmarks, in-hand manipulation tasks, and real-world experiments, demonstrating its effectiveness across different tasks and examining its capability growth through autonomous exploration.
\end{enumerate}

\section{Related Work}





\subsection{Coding Agents and Self-Evolving Harnesses}
Large language models (LLMs) support robotic manipulation through programmatic policies, where executable code connects perception, spatial reasoning, and control~\cite{liang2023code,singh2023progprompt,huang2023voxposer}. More recent coding agents generate and revise control programs during physical interaction, using native robot interfaces or dedicated tools and retaining reusable procedures~\cite{jia2026agent,chu2026openrua,huang2026rax,wang2026pyruareal}. Thus, program synthesis already provides a route beyond selecting fixed action primitives.

Self-evolving harnesses address how improvements persist across interactions. HarnessPAI revises programs and distills failures into skills~\cite{wang2026harnesspai}; DynaHarness uses execution contracts, failure attribution, and regression checks to govern capability updates~\cite{deng2026dynaharness}; and EmbodiedRSI selects informative experiments to co-evolve code and skills~\cite{song2026embodiedrsi}. ENPIRE instead automates a physical feedback loop for improving learned robot policies and their training infrastructure~\cite{xiao2026enpire}. Complementary work generates simulation tasks and training supervision~\cite{wang2024gensim,wang2024robogen}, while EmbodiedSWE expands coding-agent solutions into diverse demonstrations for VLA training~\cite{you2026embodiedswe}. EvoDex builds on these directions by connecting capability evolution with explicit dexterous contact reasoning and predictive physical feedback.

\subsection{Dexterous Robotic Manipulation}
Dexterous manipulation requires coordinated finger motion and control over changing contacts. Model-based methods address these requirements through contact-implicit planning~\cite{jiang2024contact}, while reinforcement learning supports in-hand reorientation and coordinated bimanual behaviors~\cite{openai2020learning,chen2022towards}. DexCap acquires human hand motion for imitation learning~\cite{wang2024dexcap}, and DexMimicGen expands a small set of demonstrations into bimanual dexterous trajectories~\cite{jiang2025dexmimicgen}. DexVLA and GR00T N1 extend learned action models across tasks and embodiments~\cite{wen2025dexvla,bjorck2025groot}. These routes involve policy learning or adaptation from interaction data and demonstrations. EmbodiedSWE and PyRUA-Dex provide a complementary route by synthesizing executable programs through exploration~\cite{you2026embodiedswe,ruan2026pyruadex}. EvoDex studies how contact priors, physics preview, and verified practice can improve this programmatic approach.


\section{Method}
\label{sec:method}

\begin{figure*}
    \centering
    \includegraphics[width=1\linewidth]{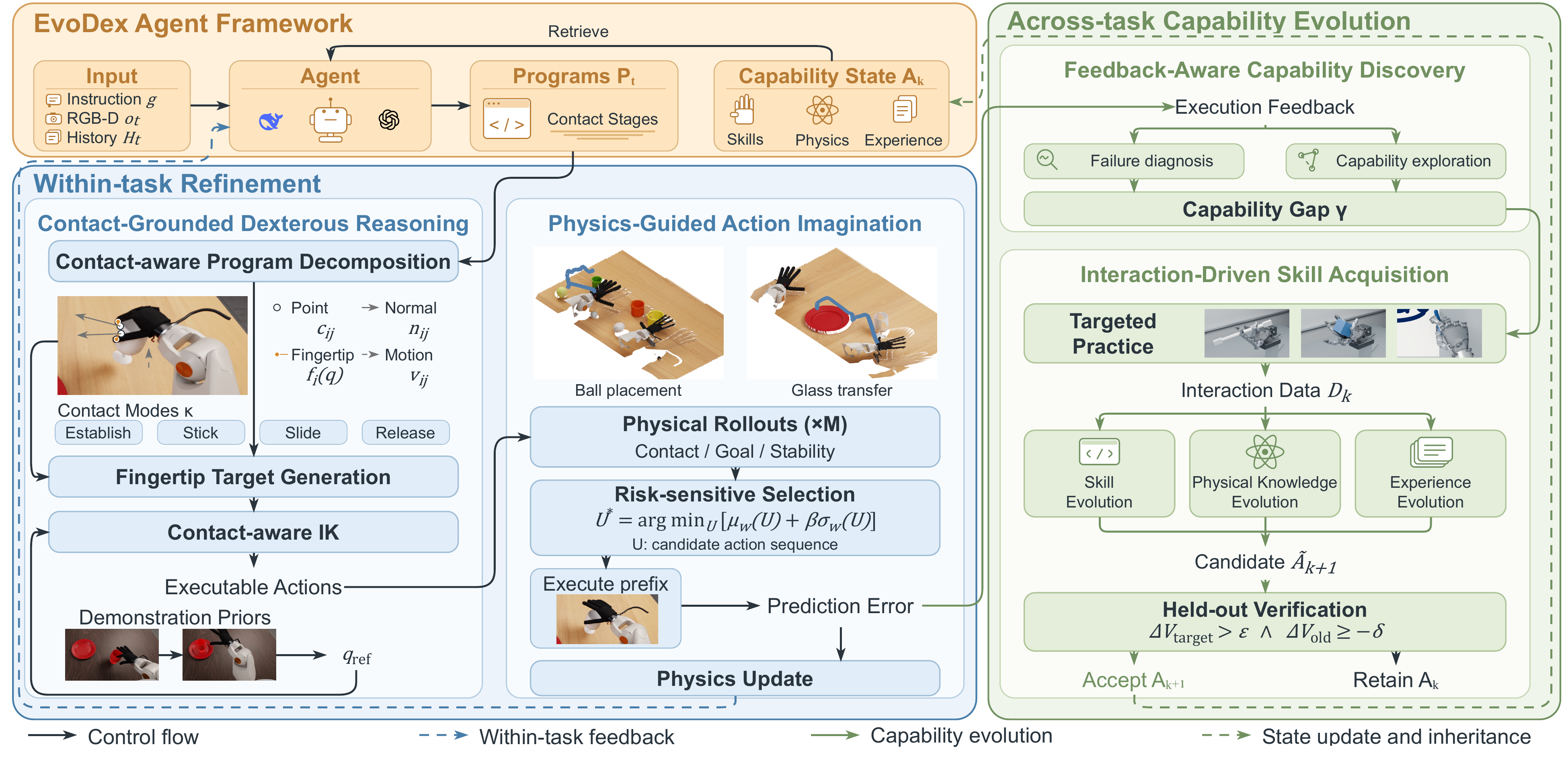}
    \vspace{-8pt}
    \caption{
    Overview of EvoDex. Within-task refinement integrates contact-grounded dexterous reasoning and physics-guided action imagination, while across-task capability evolution leverages execution feedback for progressive skill acquisition and physical knowledge refinement.
    }
    \label{fig:method}
\end{figure*}

To unlock the dexterity of MLLM-based agents and enable continual capability growth, we propose EvoDex, a self-evolving agent framework. First, we establish a unified agent harness to organize manipulation programs and persistent capabilities (Sec.~\ref{sec:harness}). Next, we leverage dexterous priors for contact-grounded reasoning and coordinated finger control (Sec.~\ref{sec:contact_planning}), followed by physics-guided action imagination to evaluate candidate actions and refine physical predictions through execution feedback (Sec.~\ref{sec:physical_imagination}). 
Finally, we enable autonomous capability discovery and interaction-driven skill acquisition, progressively expanding the agent's manipulation skills and physical knowledge through execution feedback (Secs.~\ref{sec:capability_discovery} and~\ref{sec:task_data_generation}).


\subsection{Overall Architecture of EvoDex}
\label{sec:harness}

Given a language instruction $g$, the agent takes as input RGB-D observations and robot proprioceptive feedback, collectively denoted by $o_t$, along with the interaction history $\mathcal{H}_t$. EvoDex generates executable manipulation programs through a unified harness $\mathcal{T}$, which provides interfaces for perception, contact planning, physics simulation, and robot execution.

EvoDex maintains an evolvable capability state
\begin{equation}
    \mathcal{A}_k =
    (\mathcal{S}_k,\mathcal{M}_k,\mathcal{E}_k),
    \label{eq:capability_state}
\end{equation}
where $\mathcal{S}_k$ contains reusable manipulation programs, $\mathcal{M}_k$ represents dexterous priors and physical models, and $\mathcal{E}_k$ stores accumulated interaction experience.

At each step, the agent constructs a local physical world $\mathcal{W}_t$ using current observations and physical knowledge, and retrieves task-relevant capability resources to generate candidate manipulation programs:
\begin{equation}
\begin{aligned}
    \mathcal{R}_t &=
    \operatorname{Retrieve}
    (g,\mathcal{W}_t;\mathcal{A}_k),\\
    \mathcal{P}_t &=
    \operatorname{MLLM}
    (g,o_t,\mathcal{H}_t,\mathcal{W}_t,
    \mathcal{R}_t;\mathcal{T}).
\end{aligned}
    \label{eq:program_generation}
\end{equation}

Each manipulation program integrates geometric computations, contact-aware stages, action generation, and feedback-conditioned transitions. These programs generate candidate action sequences that are evaluated through physical imagination before execution. The capability state evolves through autonomous interaction, improving the resources available for subsequent reasoning and program generation.

\subsection{Contact-Grounded Dexterous Reasoning}
\label{sec:contact_planning}

Complex dexterous manipulation requires fine-grained contact reasoning and coordinated finger movements beyond conventional spatial planning~\cite{jiang2024contact}. EvoDex leverages dexterous priors, including reference hand postures, contact topologies, and finger coordination patterns, to guide contact-aware planning and initialize a reference configuration $\mathbf{q}_{\mathrm{ref}}$.

Given a manipulation program $P$, the agent decomposes it into $L$ sequential stages, each specifying a contact configuration $\mathcal{C}^{(\ell)}$, a desired physical effect $\psi^{(\ell)}$, and a transition condition $\rho^{(\ell)}$:
\begin{equation}
    \mathcal{Z}(P)=
    \left\{
    \left(
    \mathcal{C}^{(\ell)},
    \psi^{(\ell)},
    \rho^{(\ell)}
    \right)
    \right\}_{\ell=1}^{L}.
\end{equation}

Let $\mathcal{F}$ and $\mathcal{O}$ denote the sets of robot fingers and manipulated objects, respectively. Each contact configuration is represented by a set of finger-object interactions:
\begin{equation}
    \mathcal{C}^{(\ell)}
    =
    \left\{
    (i,j,\mathbf{c}_{ij}^{(\ell)},
    \mathbf{n}_{ij}^{(\ell)},
    \kappa_{ij}^{(\ell)},
    \mathbf{v}_{ij}^{(\ell)})
    \right\}_{(i,j)\in\mathcal{A}_{\ell}},
\end{equation}
where $\mathcal{A}_{\ell}\subseteq\mathcal{F}\times\mathcal{O}$ denotes the planned contact pairs, $\mathbf{c}_{ij}^{(\ell)}$ and $\mathbf{n}_{ij}^{(\ell)}$ are the contact point and outward surface normal in the object frame, $\kappa_{ij}^{(\ell)}$ specifies the contact mode (establishment, sticking, sliding, or release), and $\mathbf{v}_{ij}^{(\ell)}$ indicates the intended relative motion direction.

The agent reasons over contact transitions to coordinate multi-finger interactions. Given the current object pose $(\mathbf{R}_{t,j},\mathbf{x}_{t,j})$, the desired fingertip position is
\begin{equation}
    \mathbf{d}_{ij,t}^{(\ell)}
    =
    \mathbf{x}_{t,j}
    +\mathbf{R}_{t,j}
    \left(
    \mathbf{c}_{ij}^{(\ell)}
    +r_i\mathbf{n}_{ij}^{(\ell)}
    \right),
\end{equation}
where $r_i$ is the effective fingertip radius. The corresponding arm and hand configuration is obtained through contact-aware inverse kinematics:
\begin{equation}
\begin{aligned}
    \mathbf{q}^{*}
    =\arg\min_{\mathbf{q}\in\mathcal{Q}}
    \quad &
    \sum_{(i,j)\in\mathcal{I}_{\ell}}
    \Big(
    \|\mathbf{f}_i(\mathbf{q})
    -\mathbf{d}_{ij,t}^{(\ell)}\|_2^2\\
    &+\lambda_n
    \|\mathbf{a}_i(\mathbf{q})
    +\mathbf{R}_{t,j}\mathbf{n}_{ij}^{(\ell)}\|_2^2
    \Big)\\
    &+\lambda_q
    \|\mathbf{q}-\mathbf{q}_{\mathrm{ref}}\|_2^2,
\end{aligned}
\label{eq:contact_ik}
\end{equation}
where $\mathcal{Q}$ is the feasible robot configuration space, $\mathcal{I}_{\ell}$ contains active contact pairs excluding release, $\mathbf{f}_i(\mathbf{q})$ and $\mathbf{a}_i(\mathbf{q})$ denote the fingertip position and outward normal, respectively, and $\lambda_n,\lambda_q$ balance contact alignment and posture regularization. We use $\lambda_n=0.09$, $\lambda_q=6.25\times10^{-4}$.

The resulting configurations are converted into coordinated arm and hand action sequences according to the specified contact modes and motion directions, and evaluated through physical imagination before execution.

\subsection{Physics-Guided Action Imagination}
\label{sec:physical_imagination}

To anticipate the physical consequences of candidate actions,
EvoDex constructs an observation-conditioned physical scene
and performs predictive rollouts under multiple physical
hypotheses. Given the current world state $\mathcal{W}_t$
and a candidate action sequence $U \in \mathcal{U}_t$,
EvoDex predicts its trajectory:
\begin{equation}
    \hat{\tau}^{(m)}
    =F(\mathcal{W}_t,U;\theta^{(m)}),
    \quad m=1,\ldots,M,
    \label{eq:imagination}
\end{equation}
where $F$ denotes the forward dynamics model and
$\theta^{(m)}$ represents a physical hypothesis initialized
from accumulated physical knowledge. Each predicted
trajectory is evaluated by:
\begin{equation}
    C^{(m)}(U)
    = C_{\mathrm{contact}}^{(m)}
    + C_{\mathrm{goal}}^{(m)}
    + C_{\mathrm{stability}}^{(m)}.
\end{equation}
where the three costs measure contact consistency, task progress, and physical stability, respectively.

To account for physical uncertainty, EvoDex selects actions
by balancing expected cost and prediction uncertainty:
\begin{equation}
    U^{*}=
    \arg\min_{U\in\mathcal{U}_t}
    \left[\mu_w(U)+\beta\sigma_w(U)\right],
    \label{eq:selection}
\end{equation}
where $\mu_w(U)$ and $\sigma_w(U)$ denote the weighted
mean and standard deviation of trajectory costs,
respectively, $w_m$ represents the normalized confidence
in hypothesis $m$, and $\beta$ controls risk aversion. We use $\beta=0.5$ in experiments.


EvoDex executes a short prefix of $U^*$ and compares
the observed outcomes with the corresponding predictions.
For each object $j \in O$, the prediction residual
$e_j^{(m)} = x_j^{\mathrm{obs}}-\hat{x}_j^{(m)}$
is used to update the hypothesis weights:
\begin{equation}
    w_m^{+}\propto w_m
    \exp\left(
    -\frac{1}{2}\sum_{j\in\mathcal{O}}
    \frac{\|\mathbf{e}_j^{(m)}\|_2^2}{\sigma_j^2}
    \right),
    \label{eq:physics_update}
\end{equation}
where $\sigma_j$ denotes the residual uncertainty scale.
The updated weights are normalized and carried forward
to subsequent rollouts and action selection, assigning
greater relative confidence to hypotheses consistent
with execution feedback.

While hypothesis reweighting favors physically consistent hypotheses, systematic prediction errors may persist.
Online residual learning enables physical adaptation from 
execution feedback~\cite{huang2024adaptive}. EvoDex learns 
systematic prediction errors in the object frame:
\begin{equation}
    \mathbf{r}_j =
    \mathbf{R}_{j,0}^{\mathsf{T}}
    (\mathbf{x}_j^{\mathrm{obs}} -
    \hat{\mathbf{x}}_j^{\mathrm{physics}}).
\end{equation}
Using accumulated interaction data, EvoDex refines physical 
predictions through action-conditioned residual correction:
\begin{equation}
    \hat{\mathbf{x}}_j^{\mathrm{hybrid}}
    =
    \hat{\mathbf{x}}_j^{\mathrm{physics}}
    +
    \mathbf{R}_{j,0}
    \mathbf{B}^{\mathsf{T}}\phi(\mathbf{z}_j),
    \label{eq:hybrid_dynamics}
\end{equation}
where $\mathbf{R}_{j,0}$ is the initial object orientation, 
$\mathbf{z}_j$ encodes object states, relative poses, actions, 
and predicted displacements, and $\phi$ is a feature mapping.
$\mathbf{B}$ is updated online via Bayesian ridge regression, 
improving subsequent physical predictions.

\subsection{Feedback-Aware Capability Discovery}
\label{sec:capability_discovery}

Beyond within-task refinement, EvoDex analyzes execution 
feedback, including contact discrepancies, unexpected object 
motions, tracking errors, and failed stage transitions, to 
identify capability gaps and opportunities for skill expansion.

Each candidate capability gap is characterized by a required contact or coordination pattern $\chi$, a desired physical effect $\psi$, and the corresponding interaction conditions $\mathcal{X}$:
\begin{equation}
    \gamma=(\chi,\psi,\mathcal{X}),
    \label{eq:capability_gap}
\end{equation}
where $\gamma$ denotes the identified capability gap. EvoDex identifies capability gaps through failure diagnosis 
and compositional exploration. Recurrent failures reveal 
limitations in existing skills, such as grasp instability 
during in-hand rotation, while exploring novel combinations 
of contact modes uncovers opportunities for new manipulation 
strategies.

\subsection{Interaction-Driven Skill Acquisition}
\label{sec:task_data_generation}

EvoDex autonomously executes targeted practice tasks and collects interaction data $\mathcal{D}_k$, including manipulation programs, observations, actions, predictions, and execution discrepancies. Leveraging this experience, EvoDex proposes an updated capability state:
\begin{equation}
    \widetilde{\mathcal{A}}_{k+1}
    =
    \operatorname{Evolve}
    (\mathcal{A}_k,\mathcal{D}_k),
    \label{eq:capability_evolution}
\end{equation}
through three complementary mechanisms.

\textbf{Skill Evolution} refines unsuccessful programs by adjusting contact assignments, finger coordination, and transition conditions, while distilling successful strategies into reusable, parameterized skills with explicit applicability conditions. \textbf{Physical Knowledge Evolution} updates physical hypotheses and residual corrections using execution feedback (Eqs.~\ref{eq:physics_update} and~\ref{eq:hybrid_dynamics}). \textbf{Experience Evolution} extracts contact patterns, failure modes, and corrective strategies from interaction trajectories for subsequent retrieval.

To assess whether capability updates extend beyond individual practice instances, EvoDex evaluates them on held-out development instances using fixed physical success criteria. Let $V_{\mathrm{target}}(\mathcal{A})$ and $V_{\mathrm{old}}(\mathcal{A})$ denote success rates on targeted and previously acquired capabilities, respectively. The corresponding performance changes are
\begin{equation}
\begin{aligned}
    \Delta V_{\mathrm{target}}
    &=V_{\mathrm{target}}(\widetilde{\mathcal{A}}_{k+1})
    -V_{\mathrm{target}}(\mathcal{A}_k),\\
    \Delta V_{\mathrm{old}}
    &=V_{\mathrm{old}}(\widetilde{\mathcal{A}}_{k+1})
    -V_{\mathrm{old}}(\mathcal{A}_k).
\end{aligned}
\end{equation}
EvoDex accepts updates that improve targeted capabilities without substantially degrading existing ones:
\begin{equation}
    \mathcal{A}_{k+1}=
    \begin{cases}
    \widetilde{\mathcal{A}}_{k+1},
    & \Delta V_{\mathrm{target}}>\epsilon
    \land
    \Delta V_{\mathrm{old}}\geq-\delta,\\
    \mathcal{A}_k,
    & \text{otherwise},
    \end{cases}
    \label{eq:evolution_acceptance}
\end{equation}
where $\epsilon$ and $\delta$ specify the minimum improvement and maximum tolerated degradation, respectively.

Accepted updates enrich the persistent capability state, enabling EvoDex to progressively accumulate manipulation skills and refine its physical knowledge throughout autonomous exploration.

\section{Experiments}
\label{sec:experiments}


In this section, we evaluate EvoDex from four complementary perspectives: (1) dexterous manipulation performance across three benchmarks; (2) fine-grained manipulation capabilities and applicability to real-world tasks; (3) the contributions of contact-grounded dexterous reasoning and physics-guided action imagination through ablation studies; and (4) capability improvement and skill discovery through iterative exploration across different foundation models.

\subsection{Experimental Setup}
\label{sec:experimental_setup}

\noindent\textbf{Benchmarks, Tasks, and Metrics.}
We evaluate EvoDex on three dexterous manipulation benchmarks: DexJoCo~\cite{wang2026dexjoco} (11 tasks, Rand-Obj and Rand-Full success rates), Bench2Dex~\cite{yang2026bench2dex} (26 bimanual tasks across 12 hand embodiments), and HandsOn~\cite{luo2026handson}. Beyond benchmarks, we evaluate in-hand manipulation through drawing completion and pen rotations, and real-world manipulation through apple placement, cube stacking, and bowl stacking. We further assess capability evolution by tracking success rates and skill discovery across exploration rounds.

\noindent\textbf{Models and Baselines.}
We compare EvoDex with imitation learning (IL), vision-language-action (VLA), world-action (WAM), and coding-agent methods. The Base Agent is a variant of EvoDex without within-task refinement, retaining only the harness-level repair and verification mechanisms.


\noindent\textbf{Implementation Details.}
We run GPT-6.1 Sol with Codex at the high reasoning effort and DeepSeek-V4.1-Flash with Claude Code at the max reasoning effort. We impose no additional time or token limits, restricting execution only by action-step budgets specified in official benchmark protocols. The exploration round is set to 16. 
We leverage human prior knowledge of dexterous manipulation to guide agent reasoning and execution.

\subsection{Performance on Dexterous Manipulation Benchmarks}
\label{sec:benchmark_performance}

\begin{figure}[]
    \centering
    \includegraphics[width=\columnwidth]{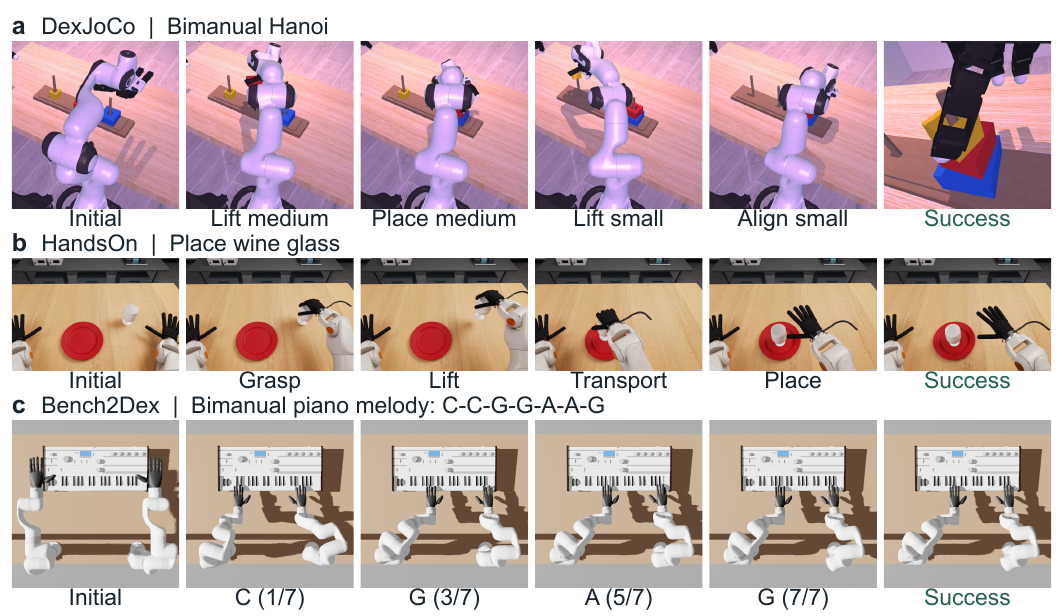}
    \caption{Examples of successful manipulation trajectories discovered through autonomous exploration: (a) bimanual Hanoi in DexJoCo, (b) wine glass placement in HandsOn, and (c) bimanual piano playing in Bench2Dex.}
    \label{fig:demo_trajectories}
\end{figure}


We evaluate EvoDex on three complementary benchmarks: DexJoCo, Bench2Dex, and HandsOn, covering task-oriented dexterity, cross-embodiment manipulation, and task generalization, respectively. The results are presented in Tables~\ref{tab:dexjoco}, \ref{tab:bench2dex}, and \ref{tab:handson}. On DexJoCo, EvoDex with GPT-6.1 Sol achieves success rates of 89.1\% and 81.8\% under Rand-Obj and Rand-Full, respectively, outperforming PyRUA-Dex~\cite{ruan2026pyruadex} and substantially surpassing IL and VLA baselines. On Bench2Dex, it achieves an average stable success rate of 57.7\%, exceeding WorldScape Policy 2.5-Preview (51.8\%). Notably, the cost-efficient DeepSeek-V4.1-Flash achieves 68.2\% and 65.5\% on DexJoCo, 23.1\% on Bench2Dex, and 20.7\% on HandsOn. These results suggest that a well-designed agent harness can unlock latent dexterity even in non-frontier models, making complex dexterous manipulation more accessible and cost-effective. Fig.~\ref{fig:demo_trajectories} further presents examples of successful exploration trajectories across the three benchmarks.



\begin{table}[t]
\centering
\small
\setlength{\tabcolsep}{4pt}
\renewcommand{\arraystretch}{1.12}
\resizebox{0.95\linewidth}{!}{
\begin{tabular}{lccc}
\toprule
\textbf{Method} & \textbf{Type} & \textbf{Rand-Obj} & \textbf{Rand-Full} \\
\midrule
Diffusion Policy (DP-T)~\cite{chi2023diffusion} & IL & 50.4 & 20.0 \\
Diffusion Policy (DP-C)~\cite{chi2023diffusion} & IL & 47.6 & 28.4 \\
ACT~\cite{zhao2023act} & IL & 35.5 & 22.7 \\
$\pi_{0.5}$~\cite{black2025pi05} & VLA & 54.1 & 40.3 \\
GR00T N1.5~\cite{bjorck2025groot} & VLA & 40.2 & 30.5 \\
PyRUA-Dex (Exploration Only)~\cite{ruan2026pyruadex} & Agent & 58.7 & 64.1 \\
PyRUA-Dex + GPT-6 Astra~\cite{ruan2026pyruadex} & Agent & 88.5 & 81.0 \\
GPT-6 Astra & Agent & -- & 78.2 \\
\midrule
EvoDex + GPT-6.1 Sol & Agent & \textbf{89.1} & \textbf{81.8} \\
EvoDex + DeepSeek-V4.1-Flash & Agent & 68.2 & 65.5 \\
\bottomrule
\end{tabular}
}
\caption{
Dexterous manipulation performance on DexJoCo under object randomization (Rand-Obj) and full randomization (Rand-Full). Results are reported as success rates (\%).
}
\label{tab:dexjoco}
\end{table}


\begin{table}[t]
\centering
\small
\setlength{\tabcolsep}{5pt}
\renewcommand{\arraystretch}{1.12}
\begin{tabular}{lcc}
\toprule
\textbf{Method} & \textbf{Type} & \textbf{Success Rate (\%)} \\
\midrule
ACT~\cite{zhao2023act} & IL & 18.1 \\
Diffusion Policy~\cite{chi2023diffusion} & IL & 4.6 \\
$\pi_{0.5}$~\cite{black2025pi05} & VLA & 27.4 \\
GR00T N1.7~\cite{bjorck2025groot} & VLA & 27.9 \\
Phoenix-MWA~\cite{zheng2026phoenix} & WAM & 45.6 \\
GigaWorld-Policy-0.6~\cite{ma2026gigaworldpolicy} & WAM & 51.4 \\
WorldScape Policy 2.5-Preview~\cite{manifold2026worldscape25} & WAM & 51.8 \\
GPT-6 Astra (Full channel only) & Agent & 26.2 \\
\midrule
EvoDex + GPT-6.1 Sol & Agent & \textbf{57.7} \\
EvoDex + DeepSeek-V4.1-Flash & Agent & 23.1 \\
\bottomrule
\end{tabular}
\caption{
Bimanual dexterous manipulation performance on Bench2Dex across diverse hand embodiments. Results are reported as average stable success rates (\%).
}
\label{tab:bench2dex}
\end{table}


\begin{table}[t]
\centering
\small
\setlength{\tabcolsep}{4pt}
\renewcommand{\arraystretch}{1.12}
\resizebox{\linewidth}{!}{
\begin{tabular}{lcccc}
\toprule
\textbf{Method}
& \textbf{Type}
& \textbf{Core-50}
& \textbf{Transfer-16}
& \textbf{Progress} \\
\midrule
OpenWAM~\cite{wang2026openwam} & WAM & 29.1 & 0.4 & 12.9 \\
FastWAM~\cite{yuan2026fast} & WAM & 26.4 & 0.0 & 11.8 \\
$\pi_{0.5}$~\cite{black2025pi05} & VLA & 24.9 & 0.1 & 11.9 \\
DM0.5~\cite{dm05} & VLA & 21.4 & 0.9 & 11.2 \\
LingBot-VLA~\cite{wu2026pragmatic} & VLA & 19.7 & 0.0 & 9.3 \\
HY-Embodied~\cite{zhang2026hy} & VLA & 18.9 & 0.0 & 6.9 \\
Motus~\cite{bi2026motus} & WAM & 18.1 & 0.1 & 12.4 \\
Spatial Forcing~\cite{li2026spatial} & VLA & 12.4 & 0.1 & 10.3 \\
Diffusion Policy~\cite{chi2023diffusion} & IL & 9.7 & -- & -- \\
GPT-6 Astra (move\_eef) & Agent & 5.2 & 1.9 & -- \\
\midrule
EvoDex + GPT-6.1 Sol & Agent & \textbf{48.0} & \textbf{3.1} & \textbf{26.0} \\
EvoDex + DeepSeek-V4.1-Flash & Agent & 20.7 & 0.6 & 13.2 \\
\bottomrule
\end{tabular}
}
\caption{
Manipulation performance on HandsOn. Core-50 and Transfer-16 report task-macro success rates (\%), while Progress measures ordered task progress on Transfer-16.
}
\label{tab:handson}
\end{table}


\subsection{In-Hand Manipulation Tasks Evaluation}

\begin{figure}[]
    \centering
    \includegraphics[width=\columnwidth]{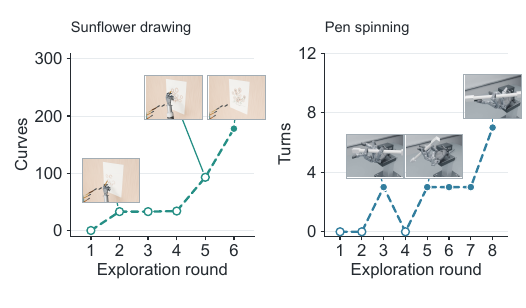}
    \vspace{-10pt}
    \caption{
    Autonomous exploration of complex in-hand manipulation, measured by the number of completed drawing curves and confirmed pen rotations across exploration rounds.
    }
    \label{fig:exploration_completion}
\end{figure}

To further assess fine-grained dexterity, we evaluate EvoDex on challenging in-hand manipulation tasks, including pen spinning, drawing, and handwriting, which require precise finger coordination, dynamic contact transitions, and adaptive tool manipulation. By learning dexterous priors from human hand poses demonstrating pen grasping and spinning, and given target images for drawing, EvoDex autonomously explores manipulation strategies to accomplish these tasks. Fig.~\ref{fig:exploration_completion} illustrates the exploration processes for sunflower drawing and pen spinning. EvoDex completes all 178 drawing curves by round~6 and achieves three confirmed pen rotations by round~3 and seven by round~8. Fig.~1 further showcases demonstrations of in-hand pen spinning, sunflower drawing, and Mona Lisa drawing. These results suggest that appropriate dexterous priors, coupled with autonomous exploration, can unlock latent in-hand manipulation capabilities in agents.

\begin{figure}[t]
    \centering
    \includegraphics[width=0.9\columnwidth]{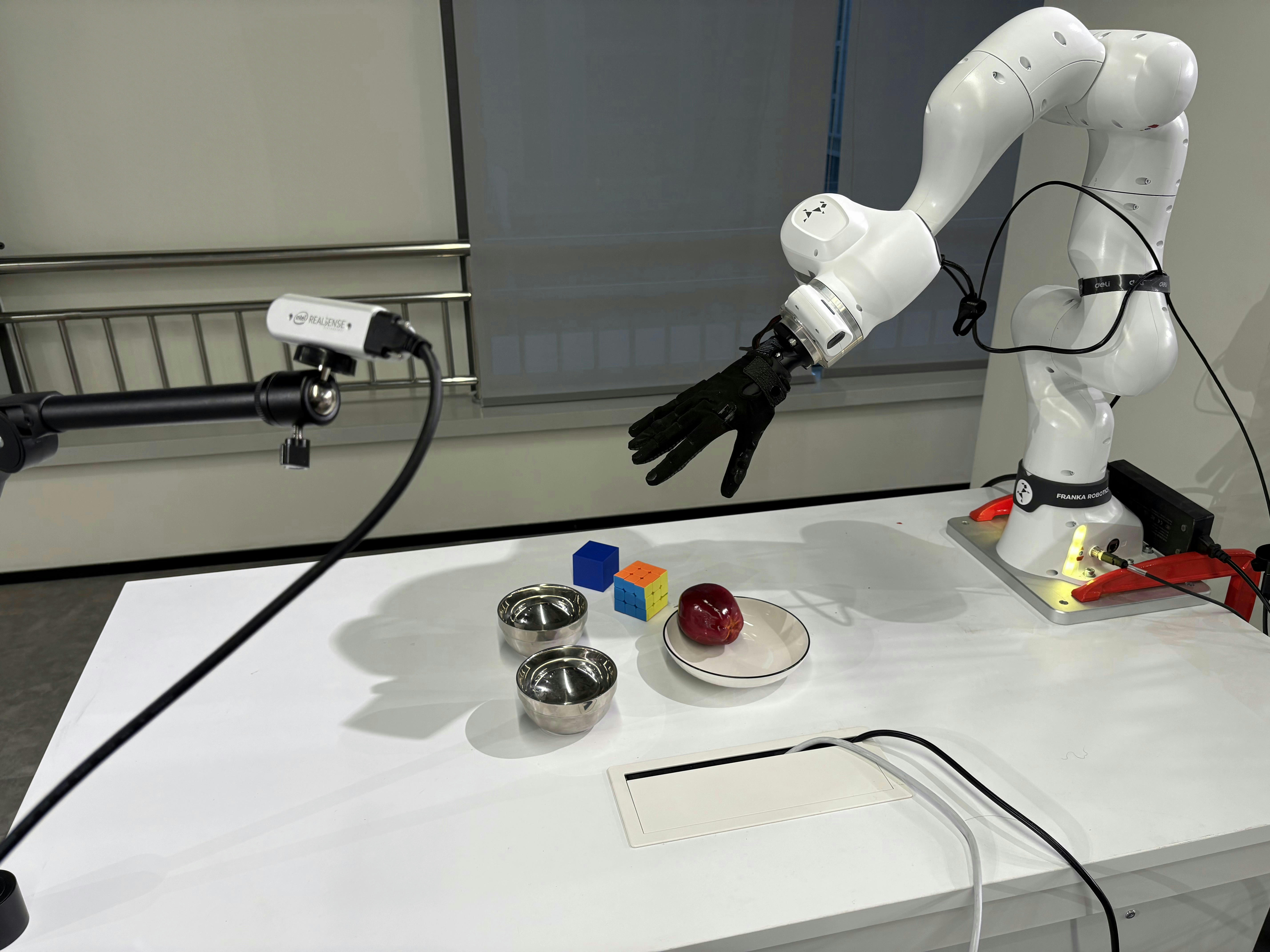}
    \caption{Real-world experimental platform comprising a Franka robotic arm, a Wuji hand, and an external Intel RealSense RGB-D camera.}
    \label{fig:real_world_setup}
\end{figure}


\begin{figure*}[t]
    \centering
    \includegraphics[width=\textwidth]{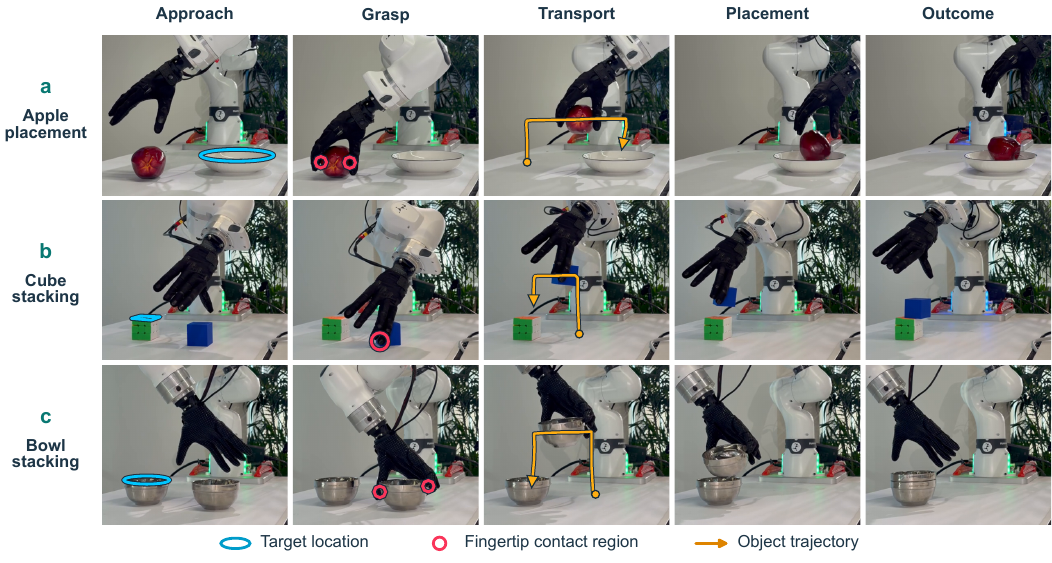}
    \caption{Real-world executions of (a) apple placement, (b) cube stacking, and (c) bowl stacking. Each row shows selected frames from one trial in chronological order. Cyan outlines mark the targets, red circles indicate apparent fingertip contact regions, and orange arrows trace approximate object centers manually sampled in the image plane.}
    \label{fig:real_world_demo}
\end{figure*}

\subsection{Real-World Evaluation}

We evaluate EvoDex on three real-world tabletop manipulation tasks: Stack Bowls, Place Apple, and Place Cube. As shown in Fig.~\ref{fig:real_world_setup}, our experimental platform consists of a Franka robotic arm equipped with a five-finger dexterous hand and an external Intel RealSense RGB-D camera observing the workspace. Over 20 trials per task, EvoDex achieves success rates of 65\%, 90\%, and 80\%, respectively, yielding an overall success rate of 78.3\% (Table~\ref{tab:real_world}). Fig.~\ref{fig:real_world_demo} shows one successful execution of each task. These results demonstrate the applicability of EvoDex to real-world dexterous manipulation.

\begin{table}[t]
\centering
\small
\setlength{\tabcolsep}{4pt}
\renewcommand{\arraystretch}{1.12}
\begin{tabular}{lrrr}
\toprule
\textbf{Task} & \textbf{Successes} & \textbf{Trials} & \textbf{Success Rate (\%)} \\
\midrule
Bowl Stacking  & 13 & 20 & 65 \\
Apple Placement  & 18 & 20 & 90 \\
Cube Stacking & 16 & 20 & 80 \\
\midrule
Overall & 47 & 60 & 78.3 \\
\bottomrule
\end{tabular}
\caption{Real-world manipulation performance of EvoDex across three tabletop tasks, with 20 trials per task.}
\label{tab:real_world}
\end{table}

\subsection{Ablation Studies}
\label{sec:ablations}

We conduct an ablation study of EvoDex on DexJoCo to assess the contributions of CGDR and PGAI across two foundation models. Removing CGDR reduces success rates from 81.8\% to 75.5\% for GPT-6.1 Sol and from 65.5\% to 30.9\% for DeepSeek-V4.1-Flash, while removing PGAI reduces them to 77.5\% and 50.9\%, respectively. The full EvoDex outperforms the Base Agent by 7.3  and 38.2 percentage points, highlighting the complementary benefits of both modules, particularly for the cost-efficient backbone.




\begin{table}[t]
\centering
\small
\setlength{\tabcolsep}{7pt}
\renewcommand{\arraystretch}{1.15}
\resizebox{1\linewidth}{!}{
\begin{tabular}{llccc}
\toprule
\textbf{Backbone}
& \textbf{Variant}
& \textbf{CGDR}
& \textbf{PGAI}
& \textbf{Success Rate (\%)} \\
\midrule
\multirow{4}{*}{GPT-6.1 Sol}
& Base Agent & No & No & 74.5 \\
& w/o CGDR & No & Yes & 75.5 \\
& w/o PGAI & Yes & No & 77.5 \\
& \textbf{EvoDex (Full)} & Yes & Yes & \textbf{81.8} \\
\midrule
\multirow{4}{*}{DeepSeek-V4.1-Flash}
& Base Agent & No & No & 27.3 \\
& w/o CGDR & No & Yes & 30.9 \\
& w/o PGAI & Yes & No & 50.9 \\
& \textbf{EvoDex (Full)} & Yes & Yes & \textbf{65.5} \\
\bottomrule
\end{tabular}
}
\caption{
Ablation study of EvoDex on DexJoCo across two foundation models. CGDR and PGAI denote contact-grounded dexterous reasoning and physics-guided action imagination, respectively.
}
\label{tab:ablation}
\end{table}


\subsection{Autonomous Capability Evolution}
\label{sec:capability_expansion}

We evaluate the autonomous capability evolution of EvoDex through task-level performance growth on DexJoCo and skill-level accumulation on Bench2Dex.

\begin{figure}[]
    \centering
    \includegraphics[width=1\linewidth]{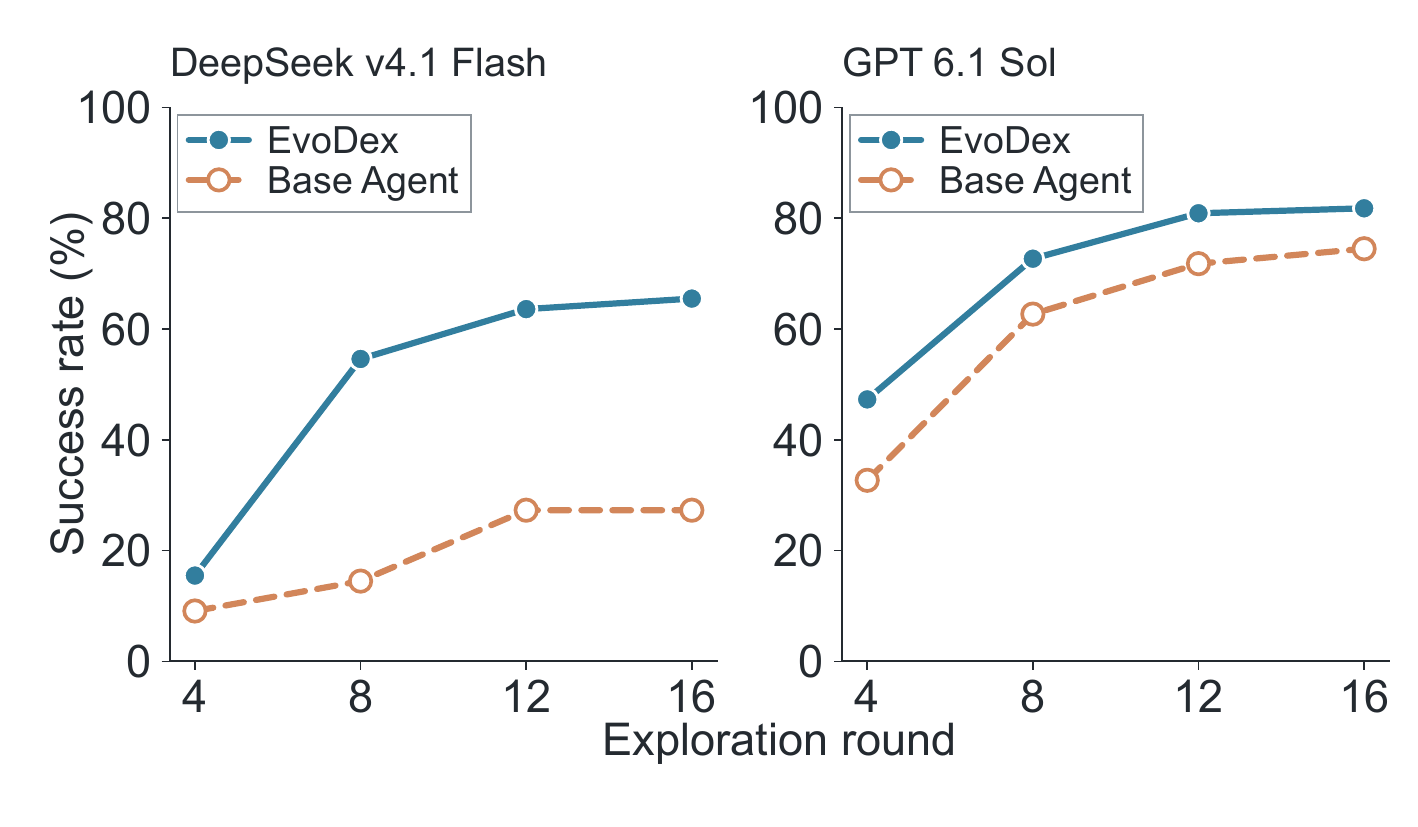}
    \caption{
    Manipulation performance across exploration rounds on DexJoCo, comparing EvoDex with the Base Agent under two foundation models.
    }   
    \label{fig:evodex_rounds}
\end{figure}

\paragraph{Task-Level Performance Growth}
As shown in Fig.~\ref{fig:evodex_rounds}, EvoDex progressively improves manipulation performance on DexJoCo across exploration rounds. After 16 rounds, EvoDex achieves success rates of 81.8\% and 65.5\% with GPT-6.1 Sol and DeepSeek-V4.1-Flash, outperforming the Base Agent by 7.3 and 38.2 percentage points, respectively. These gains highlight the effectiveness of autonomous exploration, particularly with a cost-efficient backbone.

\begin{figure}[]
    \centering
    \includegraphics[width=\columnwidth]{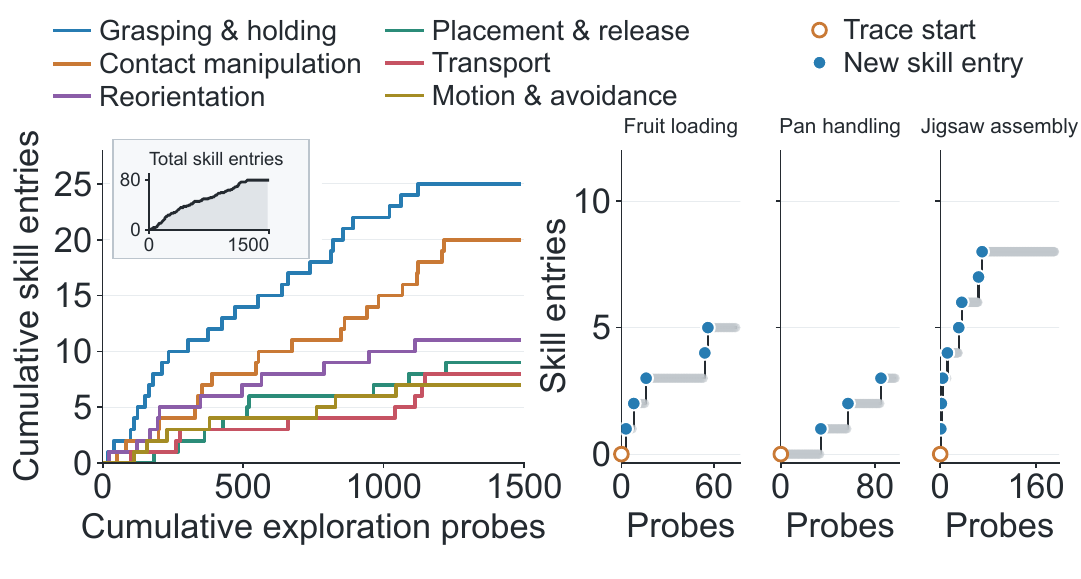}
    \caption{
    Progressive skill accumulation during autonomous exploration on Bench2Dex, showing cumulative skill entries across six capability categories and representative task-level discovery trajectories.
    }
    \label{fig:skill_discovery}
\end{figure}

\paragraph{Skill-Level Capability Accumulation}
Beyond task-level performance, we examine skill discovery during Bench2Dex exploration. We define a probe as a local action trial that may span multiple simulation steps. As shown in Fig.~\ref{fig:skill_discovery}, EvoDex accumulates 80 distinct skill entries across 1,481 probes from 71 exploration histories, spanning six capability categories. Grasping and holding (25 entries) and contact manipulation (20 entries) account for the largest categories. These results illustrate progressive skill accumulation through autonomous physical interaction.


\subsection{Failure Analysis}
\label{sec:failure_analysis}

\begin{figure}[]
    \centering
    \includegraphics[width=\columnwidth]{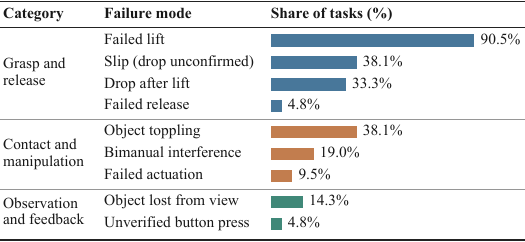}
    \caption{Failure modes in HandsOn Core-50 tasks. A task can exhibit multiple failure modes.}
    \label{fig:handson_failure}
\end{figure}

We analyze the failure modes encountered during exploration on HandsOn. As shown in Fig.~\ref{fig:handson_failure}, failed lifts were the most common failure mode, occurring in 90.5\% of the analyzed tasks. This proportion was more than twice that of either object toppling or slipping without a confirmed drop (38.1\% each).

The robot also dropped an object after lifting it in 33.3\% of these tasks. Bimanual interference (19.0\%) and losing sight of the object (14.3\%) were less common. This pattern suggests that EvoDex struggles most with establishing a stable grasp at lift-off, although maintaining the grasp after lift-off remains a substantial challenge.

\section{Conclusion and Future Work}
\label{sec:conclusion}

We present EvoDex, a self-evolving agent framework that integrates within-task refinement and across-task capability evolution for complex dexterous manipulation. By grounding agent reasoning in dexterous priors and predictive physical feedback, EvoDex enables coordinated multi-finger manipulation and 
progressively accumulates manipulation skills and physical knowledge through autonomous exploration.
Experiments across dexterous manipulation benchmarks, challenging in-hand tasks, and real-world scenarios demonstrate its effectiveness across foundation models and its potential for progressive capability growth. In future work, we will explore deploying EvoDex on a broader range of complex dexterous manipulation tasks, particularly on physical robotic hands. Ultimately, we envision dexterous agents that continuously discover, acquire, and refine manipulation skills through physical interaction, extending beyond predefined skill repertoires toward greater versatility and autonomy.

\bibliographystyle{plainnat}
\bibliography{references}

\clearpage
\newpage
\newpage


\onecolumn

\appendix
\section*{Exploration Examples}

\begin{figure*}[!htbp]
  \includegraphics[width=\textwidth]{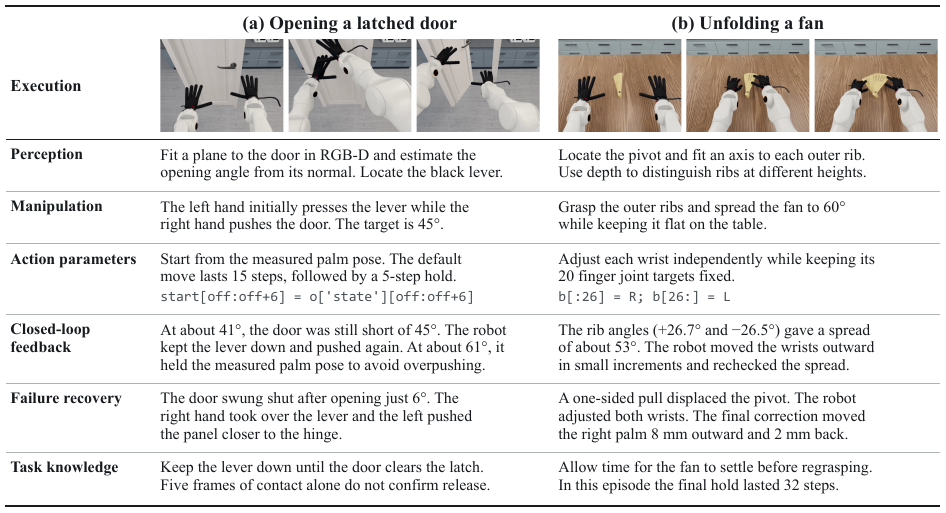}
  \captionof{figure}{Execution frames and feedback from two bimanual tasks. The columns trace how EvoDex interprets observations and revises its actions when (a) opening a latched door and (b) unfolding a fan.}
  \label{fig:bimanual_replays}
\end{figure*}

We present representative examples from the autonomous exploration process of EvoDex in Fig.~\ref{fig:bimanual_replays}. These examples illustrate how the agent perceives the environment, formulates manipulation strategies, parameterizes actions, and iteratively refines its behavior through interaction with the environment. We further highlight how the agent recovers from failed attempts and extracts reusable task knowledge from exploration experience. Two bimanual manipulation tasks, opening a latched door and unfolding a fan, are provided as illustrative examples.

\par\noindent\textbf{Opening a latched door.}
EvoDex estimated the opening angle from the normal of a plane fitted to the door panel in the RGB-D observation. The left hand initially pressed the lever while the right hand pushed the panel. When the door opened only $6^\circ$ and swung shut, EvoDex switched the roles of the two hands. The right hand pressed the lever while the left pushed the panel closer to the hinge. At $41^\circ$, the door was still short of the $45^\circ$ target, so the robot kept the lever depressed and pushed again. The next measurement was approximately $61^\circ$. Having overshot the target, the robot held its current palm pose to avoid pushing farther.

\medskip
\par\noindent\textbf{Unfolding a fan.}
EvoDex located the pivot and estimated the orientation of each outer rib. A pull on one side displaced the pivot, so the robot adjusted both wrists while keeping the finger joint targets fixed. The measured rib angles of $+26.7^\circ$ and $-26.5^\circ$ implied a spread of $53.2^\circ$, leaving a gap of $6.8^\circ$ to the $60^\circ$ target. The robot moved the wrists outward in small increments and reestimated the spread after each adjustment. In the final correction, the right palm moved 8~mm outward and 2~mm back. The robot then held the pose for 32 steps to let the fan settle.


\end{document}